\documentclass[conference]{IEEEtran}
\IEEEoverridecommandlockouts
\usepackage{times}

\usepackage[numbers]{natbib}
\usepackage{multicol}
\usepackage[bookmarks=true]{hyperref}
\usepackage{amsmath,amssymb}
\usepackage{booktabs}
\usepackage{graphicx}
\usepackage{url}
\usepackage{xcolor}

\newcommand{\sysname}{System~0.5}
\newcommand{\pifive}{$\pi_{0.5}$}
\newcommand{\nominal}{nominal}
\newcommand{\Nominal}{Nominal}
\newcommand{\Du}{\Delta u}

\newcommand{\RSmean}{72.7}
\newcommand{\RScleanbase}{97.6}
\newcommand{\JPmean}{68.1}
\newcommand{\JPfreebase}{95.5}
\newcommand{\RScold}{+15.5}
\newcommand{\RSwarm}{+21.0}
\newcommand{\JPcold}{+11.9}
\newcommand{\JPwarm}{+11.5}
\newcommand{\ABnomfwdlong}{30.9}
\newcommand{\ABourslong}{9.8}
\newcommand{\ABnohistall}{9.3}
\newcommand{\ABcmdout}{25.6}
\newcommand{\ABoneout}{66.9}
\newcommand{\ABfreeall}{6.1}
\newcommand{\ABpassall}{9.9}
\newcommand{\ABoursall}{6.2}
\newcommand{\Qout}{84.7}
\newcommand{\Qoutpass}{76.9}
\newcommand{\Qnom}{97.5}
\newcommand{\Qnompass}{92.5}
\newcommand{\NJrsbase}{51.8}
\newcommand{\SDn}{ten}
\newcommand{\HWdemos}{29}
\newcommand{\HWnN}{30}
\newcommand{\HWexecPass}{44\%}
\newcommand{\HWtePass}{9.0}
\newcommand{\HWteAdapt}{1.8}
\newcommand{\HWteOurs}{1.2}
\newcommand{\HWtkPass}{16}
\newcommand{\HWtkAdapt}{16}
\newcommand{\HWtkOurs}{21}
\newcommand{\HWtsPass}{114}
\newcommand{\HWtsAdapt}{62}
\newcommand{\HWtsOurs}{54}
\newcommand{\HWpTrack}{9\times10^{-10}}
\newcommand{\HWpSucc}{0.063}
\newcommand{\JPbasemean}{56.6}
\newcommand{\RSbasediff}{2.7}
\newcommand{\JPbasediff}{0.2}
\newcommand{\ABredall}{38}
\newcommand{\NJrsrepU}{7.5}
\newcommand{\NJjprepU}{4.9}
\newcommand{\RSgainoursU}{21.0}
\newcommand{\JPgainoursU}{11.5}
\newcommand{\HWtered}{87}
\newcommand{\SWn}{24}
\newcommand{\SWboth}{7}
\newcommand{\SWrho}{-0.60}
\newcommand{\SWrhop}{0.001}
\newcommand{\SWdirn}{22}
\newcommand{\SWdownlo}{2}
\newcommand{\SWdownhi}{71}
\newcommand{\TBePass}{5.9}
\newcommand{\TBsPass}{76.9}
\newcommand{\TBeOurs}{4.2}
\newcommand{\TBsOurs}{89.4}
\newcommand{\TBeCmd}{14.7}
\newcommand{\TBsCmd}{27.5}
\newcommand{\TBrefdiff}{61.9}
\newcommand{\TBn}{11}
\newcommand{\TBrho}{-0.94}
\newcommand{\XVoftpass}{59.7}
\newcommand{\XVoftours}{75.6}
\newcommand{\XVgrpass}{59.4}
\newcommand{\XVgrours}{80.0}

\begin{document}

\urldef{\projectURL}\url{https://devsangho.github.io/System0.5-public/}
\title{System 0.5: Learning to Restore Nominal VLA Execution Under Unknown Low-Level Changes}

\author{\IEEEauthorblockN{Sangho Yun$^{1}$, Minsoo Kim$^{2}$, and Hwanjo Yu$^{1,2}$}%
\thanks{$^{1}$Department of Computer Science and Engineering,
POSTECH, Pohang, South Korea.}%
\thanks{$^{2}$Graduate School of Artificial Intelligence,
POSTECH, Pohang, South Korea.}%
\thanks{Correspondence to: Hwanjo Yu
\mbox{\textless hwanjoyu@postech.ac.kr\textgreater}.}%
\thanks{Project page: \projectURL.}}

\maketitle

\begin{abstract}
Vision-language-action (VLA) policies output action chunks that a controller and the robot body, jointly termed System~0, convert into motion.
During deployment, System~0 departs from the \textit{nominal} System~0 under which the demonstrations were recorded, so a chunk no longer produces its \nominal{} execution, the motion that the \nominal{} System~0 produces from the same state.
We hypothesize that this difference, the tracking error, is one cause of the loss of task success, and that reducing it within each chunk recovers success.
We propose \sysname{}, a layer between a frozen VLA and System~0 that corrects each command toward the \nominal{} execution of its chunk.
\sysname{} estimates the dynamics of System~0 from its own recent commands and the measured motion during the task, without a separate identification phase, and is trained in simulation through a learned forward model, without reinforcement learning.
Under eight changes of System~0 whose form is absent from training, \sysname{} raises the LIBERO success of \pifive{} from \Qoutpass\% to \Qout\% and outperforms four baselines.
The same layer trained toward the command instead lowers success to \ABcmdout\%, which supports the \nominal{} execution as the reference.
Trained only on rollouts of \pifive{}, the layer also raises the success of OpenVLA-OFT and GR00T~N1.7 under the same changes without retraining.
On a real UR5e, a layer retrained in a simulator fitted to that robot lowers the tracking error in free motion by \HWtered\% and cuts the median task time by more than half.
\end{abstract}

\section{Introduction}
Vision-language-action (VLA) policies such as \pifive{}~\cite{pi2025pi05} and OpenVLA-OFT~\cite{kim2025oft} map camera images and a language instruction to action chunks.
A chunk is a short sequence of end-effector commands, one per control tick, that a controller and the robot body turn into motion~\cite{khatib1987osc}.
As in Helix~\cite{figure2026helix02}, we call the controller and the body System~0.
A policy's \textit{nominal} System~0 is the one under which its demonstrations were recorded.
A chunk's \nominal{} execution is the motion that the \nominal{} System~0 produces from the state in which the chunk starts.

\begin{figure}[t]
\centering
\includegraphics[width=\columnwidth]{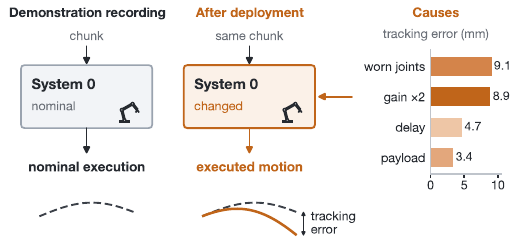}
\caption{A chunk executes its \nominal{} motion under the System~0 of the demonstration recording (\nominal{}) but a different motion after deployment, once System~0 has changed.
Bars show the mean tracking error over six chunks of one LIBERO episode for four causes: worn joints (more friction and backlash, less stiffness), a doubled controller gain, a 150\,ms command delay and a 10\,N payload.}
\label{fig:problem}
\end{figure}

During deployment, System~0 departs from the \nominal{} one. Joint friction and backlash vary with temperature, transmissions wear, payloads change~\cite{jparc2026,taming2026}, and policies run under controller gains or execution rates that differ from those of their demonstrations~\cite{arachchige2025sail,liberorig2026,phretune2026}.
The policy does not observe this change, and its chunk now produces a motion that differs from the \nominal{} execution (Fig.~\ref{fig:problem}).
The tracking error is the distance between the two motions.
In our experiments, such changes lower the success rate of \pifive{} on LIBERO~\cite{liu2023libero} from \RScleanbase\% to \NJrsbase\% on RoboStress~\cite{taming2026} and from \JPfreebase\% to \JPbasemean\% under the joint faults of J-PARC~\cite{jparc2026}.

\begin{figure*}[t]
\centering
\includegraphics{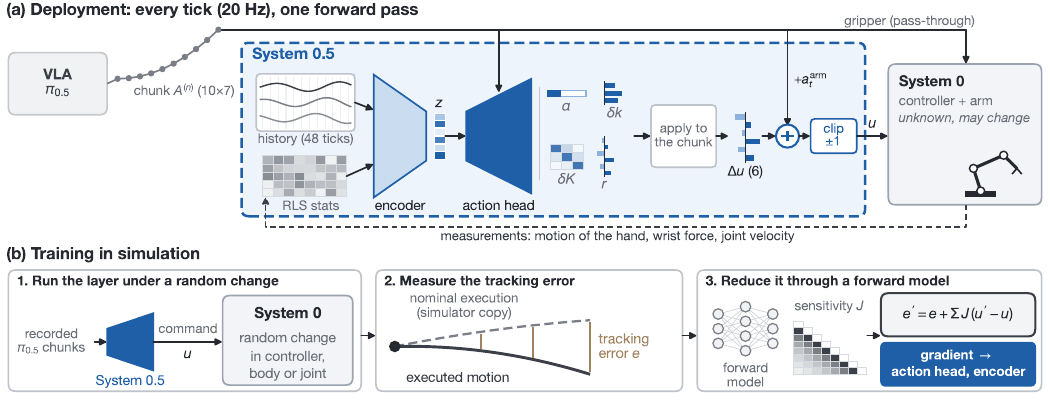}
\caption{Overview of \sysname{}. (a)~Deployment.
The encoder maps the history and recursive least-squares (RLS) statistics to a vector $z$, from which the action head outputs the terms of the correction $\Delta u$ (Section~\ref{sec:method}).
(b)~Training in simulation.
\sysname{} executes recorded \pifive{} chunks under a System~0 with a random change, and a copy of the simulator executes them under the \nominal{} System~0, which gives the tracking error $e$. The sensitivity $J$ of a forward model gives the error $e'$ of a new command $u'$, which training reduces.}
\label{fig:overview}
\end{figure*}

Existing methods address such changes in three ways.
The first adapts the policy itself~\cite{taming2026,reflectivevla2026,selfadaptivevla2026}, so its training must be repeated for every VLA.
The second makes a changed system follow a reference system~\cite{astrom1995adaptive,cheng2022l1rl,christiano2016transfer,hanna2017gat,son2026tam}, but its transfer methods match the reference over the next tick only.
The third corrects the execution below a frozen policy~\cite{jparc2026,capable2026,reground2026,phretune2026,apex2026}, with the command or the execution of a whole episode as the reference or with a separate identification phase for each change.

We hypothesize that the difference between the executed motion and the \nominal{} execution within a chunk is one cause of the loss of success, so that reducing it recovers success.
A VLA is trained on demonstrations recorded under the \nominal{} System~0, and motion that departs from them yields observations on which imitation policies degrade~\cite{ross2010efficient,ross2011dagger}.
We define the reference per chunk because the policy observes the robot state once per chunk. We do not take the command as the reference because the controller does not complete a command within one tick.

We propose \sysname{} (Fig.~\ref{fig:overview}), a layer between a frozen VLA and System~0 that corrects each command toward the \nominal{} execution of its chunk.
An encoder estimates the dynamics of System~0 from the commands and measured motion of the task itself, without a separate identification phase. An action head maps this estimate and the chunk to the correction.
We train both in simulation to reduce the tracking error through a learned forward model, without reinforcement learning.
\sysname{} reads only the chunk and the robot measurements, so it can be placed below another policy.

Under eight changes of System~0 whose form is absent from training, \sysname{} raises the success of \pifive{} from \Qoutpass\% to \Qout\%, above four baselines, and success rises more where \sysname{} lowers the tracking error more.
The same layer trained toward the command instead lowers success to \ABcmdout\%, which supports the \nominal{} execution as the reference.
Placed unchanged below OpenVLA-OFT and GR00T~N1.7~\cite{nvidia2025groot}, the layer trained on rollouts of \pifive{} raises their success from \XVoftpass\% to \XVoftours\% and from \XVgrpass\% to \XVgrours\%.
On a real UR5e, a retrained layer lowers the tracking error in free motion by \HWtered\% and more than halves the median task time.

\section{Related Work}
\label{sec:related}
\textbf{Policy adaptation.}
The first category adapts the policy itself, by online updates of its LoRA weights in the self-compensating VLA (SC-VLA)~\cite{taming2026}, by an additional encoder in Self-Adaptive VLA~\cite{selfadaptivevla2026}, or by conditioning on past outcomes in Reflective VLA~\cite{reflectivevla2026}.
Each modifies a specific VLA, so its training must be repeated for every other VLA.

\textbf{Adaptive control and sim-to-real transfer.}
The second category makes a changed system follow a reference system, such as a model~\cite{astrom1995adaptive,cheng2022l1rl}, a simulator~\cite{christiano2016transfer}, the real robot~\cite{hanna2017gat} or an ideal robot model~\cite{son2026tam}.
Its transfer methods match the reference over the next control tick only, so position error accumulated over earlier ticks persists.

\textbf{Correction below a frozen policy.}
The third category keeps the policy frozen and corrects its execution.
J-PARC~\cite{jparc2026} adds a learned residual~\cite{johannink2019residual} to the actions so that a robot with a joint fault follows the execution of a fault-free robot from the start of the episode. CAPABLE~\cite{capable2026} learns such a residual from a task reward.
PHRetune~\cite{phretune2026} fits a single scale for the controller gains before deployment, and APEX~\cite{apex2026}, like SC-VLA, corrects the command during execution with the policy's command as its reference.
ReGround~\cite{reground2026} takes the \nominal{} execution as its reference, but it first learns each change from at least 50\,s of motor babbling.

\sysname{} belongs to the third category.
J-PARC and ReGround also take the execution under the \nominal{} System~0 as their reference, and \sysname{} differs from them in three respects.
Its reference restarts from the actual state at every chunk, whereas that of J-PARC runs from the start of the episode. It needs no separate identification phase. A layer trained with one policy can be placed below another.

\section{Problem Formulation}
\label{sec:problem}
\textbf{Problem.}
A changed System~0 executes the chunks of a frozen VLA.
We seek to correct each command to keep the tracking error small, without knowing the change, the \nominal{} execution or the task outcome.

\textbf{Notation.}
The robot executes one action per control tick, which lasts 50\,ms in LIBERO.
We denote the $n$-th chunk by $A^{(n)}$, the tick at which it starts by $\tau_n$, and the action at tick $t = \tau_n + j$ by $a_t = a^{(n)}_j$.
An action consists of seven numbers between $-1$ and $1$: six translate and rotate the end effector (the hand) and form the arm part $a^{\text{arm}}_t$, and one, $g_t$, opens or closes the gripper.
A chunk contains ten actions, of which the robot executes the first five before the VLA outputs a new chunk.
\sysname{} sends the command $u_t = a^{\text{arm}}_t + \Du_t$, limited to $[-1, 1]$, and we call the case $\Du_t = 0$ pass-through.
System~0 maps the command and the full state $s_t$ of the robot and the scene to the next state, $s_{t+1} = f_\psi(s_t, u_t, g_t)$, where $\psi$ denotes the properties of System~0, such as the controller gain, the command delay, the joint friction and the payload.
We write $\psi_0$ for the \nominal{} System~0, and System~0 has changed when $\psi \neq \psi_0$.

\textbf{\Nominal{} execution and tracking error.}
Chunk $n$ starts at tick $\tau_n$ in state $s_{\tau_n}$, and its \nominal{} execution consists of the states $s^{\text{ref}}_j$ that its actions produce from this state under $\psi_0$,
\begin{equation}
s^{\text{ref}}_0 = s_{\tau_n},\qquad s^{\text{ref}}_{j+1} = f_{\psi_0}\big(s^{\text{ref}}_j,\ a^{\text{arm}}_{\tau_n+j},\ g_{\tau_n+j}\big).
\label{eq:nominal}
\end{equation}
After tick $t = \tau_n + j$, the tracking error $e_t$ is the difference between the actual state $s_{t+1}$ and the reference state $s^{\text{ref}}_{j+1}$ in the position and orientation of the hand and in the contact force.
Because the reference restarts from the actual state at every chunk, the tracking error measures only the difference arising within the current chunk, and nothing guarantees that a new chunk compensates for the error of earlier chunks.

\textbf{Choice of reference.}
Taking the \nominal{} execution as the reference is therefore a hypothesis, not a guarantee of success, and it assumes that the demonstrations contain the motion of the \nominal{} System~0.
The command coincides with it only when the controller completes each command within one tick or when the demonstrated actions are the executed motion.

\textbf{Hypotheses.}
First, under a given change, success is lower where the tracking error is larger.
Second, a layer trained toward the \nominal{} execution lowers the error and raises success, whereas the same layer trained toward the command does not.
Third, a layer that estimates the dynamics of System~0 only from its own history lowers the error under changes whose form is absent from its training.

\section{Method}
\label{sec:method}
An encoder estimates the dynamics of System~0 from the history of \sysname{}, and an action head maps this estimate to a correction (Fig.~\ref{fig:overview}a). We train both to reduce the tracking error, using a forward model only during training (Fig.~\ref{fig:overview}b).

\subsection{Estimating the dynamics of System~0 from the history}
\sysname{} keeps a history with one entry per tick, because a single tick cannot distinguish a low gain, a delay and increased friction.
The encoder maps two inputs to a 64-dimensional vector $z$: the last 48 entries, which span 2.4\,s, and recursive least-squares (RLS) statistics~\cite{ljung1999sysid}, which relate the last five commands to the current motion with a forgetting time of 20\,s.
We do not require $z$ to recover the physical parameters $\psi$, only to represent the dynamics for the action head and the forward model.

\subsection{Action head}
The action head outputs two types of terms.
The first type inverts two changes.
If a change multiplies the translation command $a$ by a matrix $G$, the inverse is $G^{-1}a$, and if it delays the command by $d$ ticks, the inverse is the action planned $d$ ticks ahead.
These terms are therefore four weights $\alpha$ on the actions planned one to four ticks ahead, a $3\times 3$ matrix $\delta K$ on the translation command and three factors $\delta k$ on the rotation command.
The training does not constrain them to equal the inverses.
The second type is a residual $r = (r^p, r^R)$ for the remaining changes, such as those whose inverse depends on the state.
From $z$, the RLS statistics, the last three entries, the current chunk, the tick index $j$ and the current sensor readings, the head computes
\begin{equation}
\begin{aligned}
\tilde A &= \bar A_0 + \textstyle\sum_{l=1}^{4} \alpha_l\,(\bar A_l - \bar A_0),\\
u^p &= (I + \delta K)\,\tilde A^p + r^p,\quad u^R = (1 + \delta k)\odot\tilde A^R + r^R,
\end{aligned}
\label{eq:head}
\end{equation}
where $\bar A_l$ is the arm part of $a^{(n)}_{\min(j+l,\,9)}$, the action planned $l$ ticks ahead, $I$ is the identity matrix, $\odot$ is the element-wise product, and the superscripts $p$ and $R$ denote the translation and rotation parts.
The correction is $\Du_t = (u^p, u^R) - \bar A_0$.

\subsection{Training on the tracking error}
\textbf{Simulator and data.}
We train \sysname{} in the LIBERO simulator, which runs on MuJoCo~\cite{todorov2012mujoco}, on the chunks that \pifive{} produced under the \nominal{} System~0 on 480 new layouts (initial arrangements of the objects) of the 40 LIBERO tasks, none of which a test uses. One episode in ten replays smooth random chunks instead.
At the start of every chunk, a copy of the simulator executes the chunk from the current state under $\psi_0$, which yields the reference of~\eqref{eq:nominal}.
In 70\% of the episodes, we apply random changes, constant within an episode, from three families, namely controller (a matrix on the translation command, stiffness, damping, delay, dead zone, backlash, speed cap, and a stiffness that depends on the error and the speed), body (joint friction, payload) and joint (friction, gravity-compensation error, backlash, compliance, lock, range limit).

\textbf{Tracking loss.}
The tracking loss is the sum of $\log(1 + x^2)$ over three errors $x$, namely the hand position error in units of 1\,cm, its orientation error in units of 0.1\,rad, and the contact force above that of the \nominal{} execution plus 5\,N, in units of 20\,N.

\textbf{Forward model.}
Training requires the derivative of the tracking loss with respect to the command. A forward model~\cite{jordan1992forward} supplies it, so training needs no reinforcement learning.
This model receives the input of the head without the chunk and predicts the motion, the wrist force and the contact force over the next eight ticks as
\begin{equation}
\hat m_{t+k} = c_k + \textstyle\sum_{i=0}^{k} J_{k,i}\,u_{t+i},\qquad k = 0,\ldots,7,
\label{eq:fwd}
\end{equation}
where $\hat m_{t+k}$ is the ten-dimensional prediction for tick $t+k$, $c_k$ does not depend on the commands, and the $10\times 6$ matrix $J_{k,i}$ is the sensitivity of this prediction to the command at tick $t+i$.
The sensitivity can be fitted only from commands that vary, so every training iteration executes the current layer with Gaussian noise on its command.
We fit the forward model with a Huber loss in the gradient steps that also update the encoder and the head, on the data of the last 16 iterations.

\textbf{Counterfactual error.}
The recorded error $e_{t+k}$ reflects the sent commands $u$, whereas the head under training issues different commands $u'$.
We estimate the error that $u'$ would have produced, the counterfactual error, as
\begin{equation}
e'_{t+k} = e_{t+k} + \textstyle\sum_{i=i_0}^{k} J_{k,i}\,\big(u'_{t+i} - u_{t+i}\big),\qquad k = 0,\ldots,7,
\label{eq:cf}
\end{equation}
where $i_0$ is the first tick of the window in the chunk of tick $t+k$, because the reference restarts at every chunk.
This estimate is of first order in $u' - u$, and $J_{k,i}$ and $u'_{t+i}$ are computed on the recorded history, not on the one that $u'$ would have produced.

\textbf{Objective and selection.}
The objective has four terms.
The first term is the tracking loss on the counterfactual error, whose gradient reaches the head and the encoder through $J$.
The second term, a mean squared error, trains the encoder to predict from $z$ a summary $\sigma(\psi)$ of 28 change parameters of the simulator, and we do not evaluate how accurately $z$ recovers them.
The last two terms penalize $\|\Du_t\|^2$, over all ticks and over the ticks under the \nominal{} System~0 only, with weights $\lambda_1 = 0.005$ and $\lambda_2 = 30$.
Neither a task reward nor a task outcome enters the objective. A pre-specified rule selects the checkpoint by its tracking error on 32 validation System~0s drawn from the training families.
Task success did influence the development. On development scenes under training changes, it motivated $\lambda_1$ and the share of \nominal{} episodes and was a pre-set check before we fixed \sysname{}. Before that, we ran no layer on the test changes or scenes.

\section{Experimental Setup}
\label{sec:setup}
\textbf{Policy and tasks.}
In simulation, we use the public \pifive{} LIBERO checkpoint.
Every evaluated task is also a training task on layouts absent from training, so the evaluation tests generalization over layouts and changes of System~0, not tasks.

\textbf{Changes.}
We apply two sets of changes to System~0.
The first set contains physical changes, the seven scenarios of RoboStress~\cite{taming2026} and six joint-fault configurations of J-PARC~\cite{jparc2026}.
Their fault types and values lie within the joint family of training, whereas their combinations over all joints and the drift within an episode do not.
The second set comprises eight changes that we constructed to differ in form from the training families.
Three are new parameterizations of trained effects, namely a command gain that depends on the direction of motion, a stiffness that varies in time and a stiffness that depends on height.
Five are dynamics absent from training, namely a curl force field, a quadratic drag, a joint-space impedance controller, quantized commands and a rate limit on commands.
Each change has one strength parameter, set to a weak, middle or strong value, and a condition is one setting of one change.
The pre-specified test (Table~\ref{tab:q2}) uses the middle setting, which we fixed before training from the success of pass-through on development scenes.
Each condition covers the same 40 scenes: the ten LIBERO-Spatial tasks in four layouts each.

\textbf{Baselines.}
We evaluate four baselines alongside pass-through and five variants of \sysname{}.
Two adapt a published method and test one design choice each, without reproducing its original protocol.
APEX~\cite{apex2026} adapts a correction of the command online, and we give it the one-tick response of the \nominal{} System~0 as its reference in place of the command.
Residual SAC learns a bounded correction by reinforcement learning, as in CAPABLE~\cite{capable2026}. It uses the tracking error as its reward in place of a task reward, and the inputs, training distribution and training-tick budget of \sysname{}.
The other two are rule-based layers of our own. Rule-based gain adapts one gain on the translation commands, and Rule-based + 4 modules adds four modules for our training families.

\textbf{Protocol.}
Each condition runs as two sequences of 20 episodes under one unchanged System~0.
\sysname{} starts a sequence with an empty history and keeps the history and the RLS statistics across its episodes, as in training. Every episode counts, so the results describe a deployment under a persistent change.

\textbf{Error measurement.}
Training reduces the tracking error in position, orientation and contact force, whereas the experiments report only its position part. This position error is the mean distance in mm between the hand and its \nominal{} execution over the first 3\,s of an episode.
After the pre-specified test, we measured this error in two runs on the same scenes, one of pass-through and \sysname{} at all three settings (\SWn{} conditions) and one of all \TBn{} methods at the middle setting.

\section{Results}
\label{sec:experiments}

\subsection{Is success lower where the tracking error is larger?}
\label{sec:cause}
\textbf{Under the same change, success rises more where the error falls more.}
In each condition, the runs with \sysname{} and with pass-through share the same System~0 and scenes and differ only in the layer.
In \SWdirn{} of the 24 conditions, success does not fall when \sysname{} lowers the error and does not rise when it raises the error. Across all 24 conditions, success rises more where \sysname{} lowers the error more (Spearman $\rho=\SWrho$, one-sided permutation $p=\SWrhop$).
Under pass-through, a stronger setting raises the error and lowers success in \SWboth{} of the eight changes, and across the \TBn{} methods success falls as the error rises (Spearman $\rho=\TBrho$).
These results relate the error to success and do not by themselves show that the error causes the loss of success.

\subsection{Does \sysname{} lower the error and raise success?}
\label{sec:remedy}
\begin{table}[t]
\centering
\caption{Changes outside the training distribution (success in \%)}
\label{tab:q2}
\begin{tabular}{@{}lrrrrr@{}}
\toprule
Method & Out $\uparrow$ & $\Delta$ & $p$ & In $\uparrow$ & Nom.\ $\uparrow$ \\
\midrule
Pass-through & 76.9 & +7.8$^*$ & 0.001 & 78.8 & 92.5 \\
Rule-based gain & 72.5 & +12.2$^*$ & $<$0.001 & 80.8 & 97.5 \\
Rule-based + 4 modules & 79.4 & +5.3$^*$ & 0.012 & 90.8 & \textbf{100.0} \\
APEX~\cite{apex2026} & 76.3 & +8.4$^*$ & $<$0.001 & 78.4 & 97.5 \\
Residual SAC & 42.8 & +41.9$^*$ & $<$0.001 & 36.6 & 85.0 \\
System~0.5 & \textbf{84.7} & -- & -- & \textbf{90.9} & 97.5 \\
\midrule
With OpenVLA-OFT & 75.6 & +15.9 & $<$0.001 & -- & 93.1 \\
With GR00T~N1.7 & 80.0 & +20.6 & $<$0.001 & -- & 92.2 \\
\bottomrule
\end{tabular}
\par\smallskip{\raggedright $\Delta$: System~0.5 minus the method on Out. In: 29 conditions from the training families. Nom.: nominal System~0. $^*$: significant after Holm's correction. Out: 8 $\times$ 40 episodes. Lower rows: System~0.5 with two other policies, $\Delta$ and $p$ relative to pass-through with the same policy (Out 59.7 and 59.4, Nom.\ 91.1 and 92.2 over 360 episodes).\par}
\end{table}
\textbf{The error falls under seven of the eight changes.}
\sysname{} lowers the position error by \SWdownlo{} to \SWdownhi\% relative to pass-through at all three settings of seven changes.
The error rises under the rate limit on commands, which bounds the change of the command within one tick and thereby the correction of \sysname{}.

\textbf{Success rises above four baselines.}
In the pre-specified test of the eight changes, \sysname{} raises success from \Qoutpass\% to \Qout\% (Table~\ref{tab:q2}), higher than pass-through and each of the four baselines (one-sided bootstrap over scenes, Holm's correction).
The \sysname{} row of Table~\ref{tab:q2} reports the lowest of \SDn{} training seeds, all of which exceed the best baseline.
Under the \nominal{} System~0, success is \Qnom\% with \sysname{} and \Qnompass\% with pass-through (Table~\ref{tab:q2}).

\subsection{Which design choices does the gain depend on?}
\label{sec:ablation}
\begin{table}[t]
\centering
\caption{Ablations (Out of \sysname{}: mean$\pm$std over ten seeds; other cells: one run)}
\label{tab:ablation}
\begin{tabular}{@{}lrrrrr@{}}
\toprule
& \multicolumn{4}{c}{Tracking (mm) $\downarrow$} & \\
\cmidrule(lr){2-5}
Variant & All & Delay & Others & Nom. & Out $\uparrow$ \\
\midrule
Pass-through & 9.9 & 13.0 & 8.9 & 0.0 & 76.9 \\
System~0.5 & 6.2 & \textbf{9.8} & 5.0 & 0.7 & 87.2$\pm$2.3 \\
\midrule
w/o history & 9.3 & 12.4 & 8.2 & 0.4 & 80.3 \\
Nominal forward model & 11.6 & 30.9 & 5.1 & 0.7 & 86.6 \\
Target: command & 20.0 & 26.0 & 18.0 & 4.7 & 25.6 \\
Target: one-tick nominal & 13.5 & 14.6 & 13.1 & 0.3 & 66.9 \\
Unstructured head & \textbf{6.1} & 10.1 & \textbf{4.8} & 0.6 & \textbf{90.0} \\
\bottomrule
\end{tabular}
\par\smallskip{\raggedright Delay: the 8 validation System~0s with command delays of two to four ticks. Others: the other 24. Nom.: nominal System~0. Out: as in Table~\ref{tab:q2}.\par}
\end{table}
\textbf{With the command as the reference, the result reverses.}
We trained the same layer with the pose that the commands of the chunk request as the reference, keeping the seed, loss, training changes and number of iterations of \sysname{}.
This layer raises the error and lowers success (Table~\ref{tab:ablation}), under all eight changes in the run of all \TBn{} methods. It averages \TBeCmd\,mm and \TBsCmd\%, \sysname{} averages \TBeOurs\,mm and \TBsOurs\%, and pass-through averages \TBePass\,mm and \TBsPass\%.
Because the two layers differ only in their reference, we attribute the difference of \TBrefdiff{} points to the reference.
A layer trained toward the one-tick response of the \nominal{} System~0 reaches \ABoneout\%, below pass-through (Table~\ref{tab:ablation}).

\textbf{The history and the forward model lower the error.}
On the 32 validation System~0s, with the same chunks replayed for every variant, \sysname{} lowers the error over all ticks from \ABpassall{} to \ABoursall\,mm (\ABredall\%).
Without the history, the error stays at \ABnohistall\,mm, and with a forward model fitted only to the \nominal{} System~0, it rises from \ABourslong{} to \ABnomfwdlong\,mm under delays.
This shows that the history is useful for the correction, not that $z$ identifies physical parameters.
A head without the closed-form terms reaches \ABfreeall\,mm (\ABoursall\,mm for \sysname{}).

\subsection{Does the layer transfer to other policies?}
\label{sec:transfer}
\textbf{The same layer raises the success of two other policies.}
We placed \sysname{}, trained only on rollouts of \pifive{}, unchanged below OpenVLA-OFT and GR00T~N1.7, both fine-tuned on LIBERO-Spatial.
All three policies command the same LIBERO controller, and their chunks, which differ in length, are padded with the last action or cut to the ten planned actions that \sysname{} takes.
Under the eight changes at the middle setting, success rises from \XVoftpass\% to \XVoftours\% with OpenVLA-OFT and from \XVgrpass\% to \XVgrours\% with GR00T (Table~\ref{tab:q2}).
This run followed the pre-specified test, used one training seed, and tests transfer across policies, not tasks.

\subsection{Does success rise on two joint-fault benchmarks?}
\label{sec:physical}
\textbf{Success rises under the physical changes of both benchmarks.}
With pass-through (base), the physical changes lower the mean success of \pifive{} to \NJrsbase\% on RoboStress and to \JPbasemean\% under the joint faults. \sysname{} raises these values to \RSmean\% and \JPmean\%.
In the first episode of a sequence, where no history under the change exists yet, the gain is \RScold{} points on RoboStress and \JPcold{} points under the joint faults, compared with \RSwarm{} and \JPwarm{} points in the later episodes.

\textbf{The reported values serve only as a reference.}
We implemented the fault models from the published equations, used five initial states per task under the joint faults where J-PARC uses 50, and did not rerun the published methods.
Our mean base success lies within \RSbasediff{} and \JPbasediff{} points of the reported one, and relative to the base in each paper, \sysname{} improves success by \RSgainoursU{} and \JPgainoursU{} points and the best reported methods, SC-VLA and J-PARC, by \NJrsrepU{} and \NJjprepU{} points.

\subsection{Does \sysname{} apply to a real robot?}
\label{sec:hardware}
\textbf{Setup.}
At \HWnN{} object placements of a pick-and-place task on a UR5e, we ran pass-through, an online calibrator of one gain each for translation and rotation, and \sysname{} in rotating order.
\pifive{} was fine-tuned on \HWdemos{} demonstrations whose actions are executed state changes, so on this robot the \nominal{} execution coincides with the command.
Each sent pose equals the commanded step plus a pose read 0.26\,s earlier, so the arm executes only \HWexecPass{} of a step on average.
We retrained \sysname{} with the same loss in a kinematic simulator fitted to 100 earlier runs of this robot, varying the delay of the robot measurements, so this change lies within its training distribution.
An operator not blinded to the method judged success within 120\,s.

\textbf{The error and the task time fall.}
\sysname{} lowers the tracking error in free motion (chunks without contact or a gripper change) at every placement, on average from \HWtePass{} to \HWteOurs{}\,mm (pre-specified one-sided paired Wilcoxon test, $p=\HWpTrack$), below the \HWteAdapt\,mm of the calibrator.
\sysname{} succeeds in \HWtkOurs{} of \HWnN{} trials, pass-through in \HWtkPass{} ($p=\HWpSucc$) and the calibrator in \HWtkAdapt{}. The median task time, with a failure counted as 120\,s, falls from \HWtsPass{} to \HWtsOurs\,s (\HWtsAdapt\,s for the calibrator).
Because the reference coincides with the command and the change lies within the training distribution, this experiment tests neither the choice of reference nor unknown changes, and the error in free motion does not measure tracking during contact.

\section{Conclusion}
We presented \sysname{}, a layer below a frozen VLA that lowers the tracking error relative to the \nominal{} execution of each chunk by estimating the dynamics of System~0 from its own history.
Success is lower where this error is larger, and \sysname{} raises success above four baselines under changes whose form is absent from its training, the same layer trained toward the command instead lowers success below pass-through.
The layer trained with \pifive{} also raises the success of OpenVLA-OFT and GR00T~N1.7 without retraining, and a layer retrained in a simulator fitted to a UR5e more than halves the median task time on that robot.
\bibliographystyle{plainnat}
\bibliography{references}
\end{document}